%% file: main.tex
\documentclass[10pt,twocolumn,letterpaper]{article}

 \usepackage[pagenumbers]{cvpr} 

\input{preamble}

\definecolor{cvprblue}{rgb}{0.21,0.49,0.74}
\usepackage[pagebackref,breaklinks,colorlinks,allcolors=cvprblue]{hyperref}

\def\confName{CVPR}
\def\confYear{2027}

\title{High-Fidelity Dynamic 3D Reconstruction with Persistent Topology and Dense Correspondence}

\author{
\makebox[\textwidth][c]{
\begin{tabular}{cc}
\begin{tabular}{c}
\textbf{Laura Neschen}$^{1}$\\
{\tt\small laura.neschen@inria.fr}
\end{tabular}
&
\begin{tabular}{c}
\textbf{Aymen Merrouche}$^{2}$\\
{\tt\small a.merrouche@unistra.fr}
\end{tabular}
\\[1.2em]
\begin{tabular}{c}
\textbf{Stefanie Wuhrer}$^{1}$\\
{\tt\small stefanie.wuhrer@inria.fr}
\end{tabular}
&
\begin{tabular}{c}
\textbf{Jean-Sébastien Franco}$^{1}$\\
{\tt\small jean-sebastien.franco@inria.fr}
\end{tabular}
\end{tabular}
}
\\[1em]
$^{1}$ Inria center at Université Grenoble Alpes, France\\
$^{2}$ Université de Strasbourg, France
}

\begin{document}
\maketitle
\input{teaser}

\input{0_Abstract}    
\input{1_Intro}
\input{2_Related_Works}

\input{3_Method}
\input{4_Experiments}

\input{5_Conclusions}

{
    \small
    \bibliographystyle{ieeenat_fullname}
    \bibliography{main}
}

\input{X_suppl}

\end{document}

%% file: preamble.tex
\usepackage{booktabs}
\usepackage{makecell}
\usepackage{tabularx, array}
\usepackage{makecell}
\usepackage{amsmath}
\usepackage{colortbl}
\usepackage{pifont}
\usepackage{xcolor}
\usepackage{cuted}
\usepackage{float}
\usepackage{booktabs}

\newcommand{\no}{\textcolor{red}{\pmb{$\times$}}}
\newcommand{\yes}{\textcolor{green!60!black}{\pmb{$\checkmark$}}}

\newcommand{\our}{\emph{ShapeFlow}\xspace}

\newcommand{\loss}{\mathcal{L}}
\newcommand{\geomloss}{\mathcal{L}_{\mathrm{geom}}}
\newcommand{\dynamicloss}{\mathcal{L}_{\mathrm{corr}}}
\newcommand{\chamferloss}{\mathcal{L}_{\mathrm{ch}}^{t}}
\newcommand{\normalloss}{\mathcal{L}_{\mathrm{n}}^{t}}
\newcommand{\eikonalloss}{\mathcal{L}_{\mathrm{eik}}}
\newcommand{\araploss}{\mathcal{L}_{\mathrm{arap}}^{t}}
\newcommand{\temporalloss}{\mathcal{L}_{\mathrm{temp}}}
\newcommand{\latentloss}{\mathcal{L}_{\mathrm{lat}}}

\newcommand{\chamferweight}{\lambda_{\mathrm{ch}}}
\newcommand{\normalweight}{\lambda_{\mathrm{n}}}
\newcommand{\eikonalweight}{\lambda_{\mathrm{eik}}}
\newcommand{\arapweight}{\lambda_{\mathrm{arap}}}
\newcommand{\temporalweight}{\lambda_{\mathrm{temp}}}
\newcommand{\latentweight}{\lambda_{\mathrm{lat}}}

\newcommand{\numframes}{T}

\newcommand{\templatemesh}{\mathcal{M}}
\newcommand{\deformedmesh}[1]{\mathcal{M}_{#1}}
\newcommand{\targetmesh}[1]{\mathcal{Y}_{#1}}
\newcommand{\faces}{\mathcal{F}}    
\newcommand{\edges}{\mathcal{E}}

\newcommand{\vertex}[1]{\mathbf{v}_{#1}}         
\newcommand{\deformedvertex}[2]{\mathbf{v}_{#1}^{#2}} 
\newcommand{\numvertices}{V}                       

\newcommand{\sdf}{s}                             
\newcommand{\smoothedsdf}{\tilde{s}}             
\newcommand{\grid}{\mathcal{G}}                
\newcommand{\sdfgrad}[1]{\nabla \sdf(#1)}      

\newcommand{\defnet}{D}                          
\newcommand{\posenc}{\gamma}                     
\newcommand{\numfreqs}{L}                       
\newcommand{\latentcode}[1]{\mathbf{z}_{#1}}    
\newcommand{\latentdim}{d_z}                     

\newcommand{\defpoints}[1]{\mathcal{P}_{#1}}     
\newcommand{\tgtpoints}[1]{\mathcal{Q}_{#1}}     
\newcommand{\surfnormal}[1]{\mathbf{n}_{#1}}     
      
\newcommand{\corr}[1]{#1'}                        
\newcommand{\ptdist}[2]{\mathrm{dist}(#1,\,#2)}   

\newcommand{\rotation}[1]{\mathbf{R}_{#1}}

\newcommand{\mcvertex}{\mathbf{v}}               
\newcommand{\cubevert}[1]{\mathbf{c}_{#1}}       
\newcommand{\mcparam}{\alpha}

%% file: teaser.tex
\begin{strip}
    \centering
    \includegraphics[width=\textwidth]{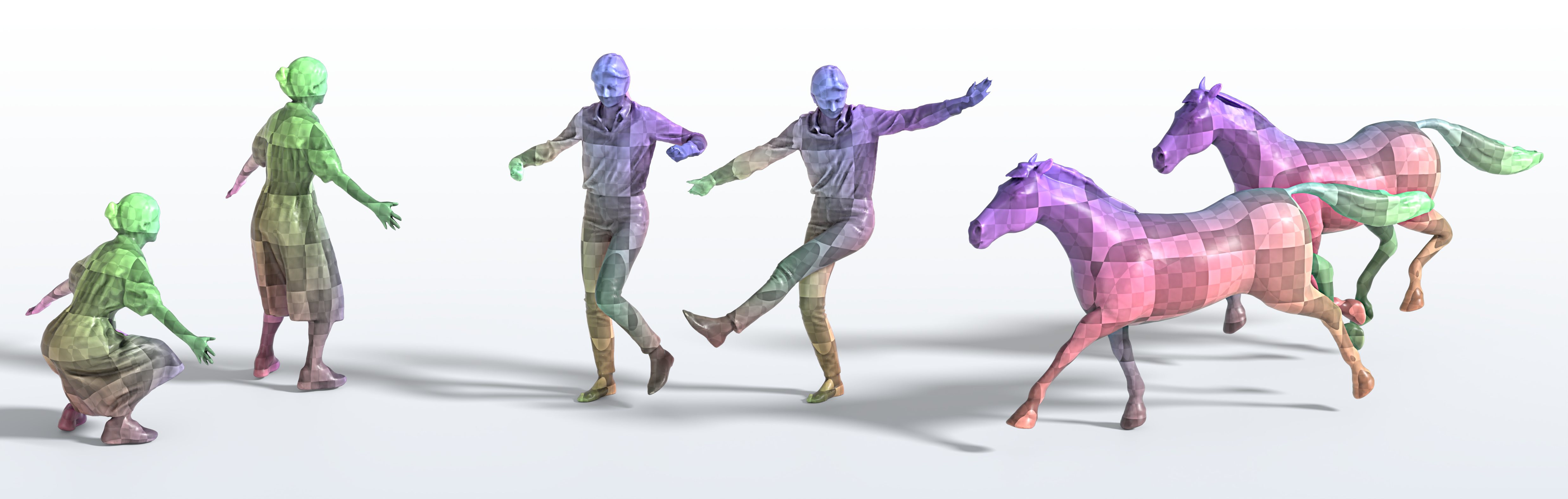}
    \captionsetup{hypcap=false}
    \captionof{figure}{We present \our, a 4D representation that recovers temporally consistent, high-fidelity reconstructions of arbitrary deforming objects from temporal observations. The resulting dynamic mesh has persistent topology, enabling to extract dense temporal correspondences. The figure shows results on three different datasets, namely 4D-DRESS, 4DHumanOutfit and \textit{mv-DG-Mesh}.
    }
    \label{fig:teaser}
\end{strip}

%% file: 0_Abstract.tex
\begin{abstract}

We present ShapeFlow, a method for high-fidelity reconstruction of arbitrary deforming objects, ensuring persistent topology and dense temporal correspondences. Existing methods face different limitations: mesh deformation models typically rely on a predefined template, while neural 4D representations do not necessarily preserve consistent surface topology over time. To address these limitations, we introduce a new 4D representation that combines implicit, explicit and sparse elements.

Given temporal observations of visual data, ShapeFlow represents the dynamic object as an implicit canonical shape and an explicit as-rigid-as-possible deformation model. Implicit and explicit geometry are linked through differentiable mesh extraction. This allows to simultaneously model geometry of arbitrary objects and extract dense correspondences over time. A sparse grid structure ensures efficient processing and mesh extraction at high resolution. The output is a high-fidelity deforming mesh with persistent surface topology, which benefits many downstream applications such as texture transfer or animation.

Experiments demonstrate that ShapeFlow outperforms state-of-the-art correspondence methods, and performs on par with strong baselines for dynamic 3D reconstruction, while offering the advantage of producing a persistent topology.

\end{abstract}

%% file: 1_Intro.tex
\section{Introduction}
\label{sec:intro}

Reconstructing arbitrary deforming objects from temporal observations of visual data is a long-standing problem in computer vision with applications in motion capture, augmented reality, and robotics. Achieving temporally persistent topology and dense correspondences enables a variety of downstream tasks such as tracking, texture transfer, animation, and temporal analysis.

The problem is challenging, as it rests on two fundamental geometric estimation challenges that must be addressed simultaneously. On the one hand, it relies on reconstructing high quality surfaces of observed shapes, and correctly expressing shape detail. On the other hand, it needs to establish robust, multi-frame temporal correspondences between dense surface points.
Both require specific models and estimation strategies, and jointly determine the quality of the whole.

Because of this intrinsic difficulty, the two goals are often examined in isolation, {\em i.e.}~in the 3D reconstruction, and 3D shape matching and tracking subcommunities. Shape correspondence methods, for instance, establish point-to-point mappings between observed shapes \cite{Merrouche_2023_BMVC, groueix20183d, eisenberger2021neuromorph, ovsjanikov2012functional, litany2017deep, cao2023unsupervised}. Although some approaches can handle topological artifacts \cite{bastianxie2024hybrid, roetzer2026fast}, they typically focus on correspondences between pairwise shapes, leaving the problem of recovering a shared canonical shape unresolved.

Other methods often introduce constraining hypotheses to reduce the problem. Among the most prominent subfields, model-based estimation fixes the estimated shape class to estimate motion and shape refinements, by {\em e.g.}~picking an observed shape or assuming known human semantics and generic shape \cite{loper2023smpl, zuffi20173d, alldieck2018detailed, von2018recovering, palafox2021npms, palafox2022spams}, which in turn restricts expressivity with general clothing or non-human subjects.

In recent years, differentiable rendering 4D models have brought a renewed perspective, by including neural radiance in the modeling chain, with implicit volumetric \cite{lombardi2019neuralvolumes, shao2023tensor4d}, surface \cite{ebbed2026moangelo, liu2025dynamic} or point-based \cite{wu20244d, luiten2024dynamic, zhang2025dynamic} geometric support. However, these generally do not recover a surface with fixed topology and dense temporal correspondences; or often forego any surface model altogether. 
Our key observation is that any standalone representation, such as an explicit mesh or implicit geometry, fails to simultaneously provide explicit surface correspondence and flexible, topology-agnostic geometry with high fidelity.

To address both 3D geometric and correspondence challenges simultaneously, our stance is to rely on a small set of hypotheses. First, we assume that any observed shape is related to a single underlying {\em intrinsic} topology, inferred in canonical space, which explains input meshes and their \textit{observed} topology, assumed to result from deformation and self-contact of the intrinsic one. Second, we assume that observed motion is near-isometric and that dense correspondences are to be established with the intrinsic shape defined above.

Building on these assumptions, we present \our, a method for dynamic reconstruction of non-rigidly deforming objects from a temporal sequence of 3D shapes, given either directly or reconstructed from multi-view videos using a state-of-the art static reconstruction method \cite{toussaint2025probesdf}. At the core of \our is a unified representation that couples explicit and implicit geometry, enabling dynamic surface reconstruction while preserving the flexibility of an implicit representation. Explicit geometry is represented as a triangle mesh, while implicit geometry is represented as a signed distance field (SDF) in canonical space. To allow for efficient processing and reconstruction of high-fidelity geometry, it is implemented as a sparse grid that supports spatial operations including convolution, gradient computation and mesh extraction. Our method returns a temporally consistent, deforming shape with dense correspondence through the shared canonical mesh.

Our main contributions are:
\begin{itemize}
    \item Dynamic object and motion reconstruction from a temporal sequences of 3D shapes.
    \item Persistent mesh topology and dense temporal correspondences, despite non-rigid motion and topology changes in the observations.
    \item A sparse spatial representation for high-frequency geometric detail, supporting differentiable marching cubes. 
    \item Strong performance across shape correspondence and video-based dynamic reconstruction benchmarks, outperforming correspondence methods and remaining competitive with reconstruction methods.
\end{itemize}

%% file: 2_Related_Works.tex
\section{Related Work}

Reconstructing dynamic objects with temporally consistent surface correspondence requires a representation that captures high-fidelity geometry, supports expressive deformation, and maintains consistent surface correspondence over time---requirements that existing methods typically fulfill only in part. Existing approaches address different aspects of the problem: shape matching methods establish correspondences between static shapes, assuming that their geometry is already available, while video-based reconstruction methods jointly recover dynamic geometry and possibly temporal correspondences from visual observations.

We therefore position and evaluate our method in two complementary settings. In the first, per-frame 3D geometry is already available and the task is to establish correspondences between the frames. In the second, dynamic geometry and correspondences must be recovered jointly from videos. Accordingly, we first review representations for dynamic shapes, discuss their strengths and limitations, and motivate the use of hybrid representations (Sec.~\ref{sec:representations}). We then examine correspondence methods for 3D shapes (Sec.~\ref{sec:correspondence_methods}) and video-based dynamic reconstruction methods (Sec.~\ref{sec:video_methods}), which tackle the problem from different perspectives.

\subsection{Representations for Dynamic Shapes}
\label{sec:representations}

A representation suited to our task must meet two requirements: it must support dense tracking over time, and it must capture arbitrary object geometries.
Deformable meshes are a standard geometry representation for dynamic objects, providing explicit surface geometry and vertex-level correspondence across frames, which makes them well suited for dense tracking. Furthermore, they make it easy to incorporate deformation priors such as as-rigid-as-possible (ARAP)~\cite{sorkine2007rigid} or Laplacian regularization~\cite{nealen2006laplacian} in the optimization process.
However, existing methods typically rely on a template with fixed mesh topology during optimization~\cite{de2007marker, robertini2017multi}, making them less flexible when the underlying object geometry is unknown.

Implicit surface representations, such as occupancy fields \cite{OccupancyFlow} or Signed Distance Functions (SDF) \cite{park2019deepsdf}, can encode arbitrary object topologies and are widely used in the fields of motion reconstruction \cite{OccupancyFlow} and neural rendering \cite{wang2021neus, toussaint2025probesdf}. However, extending these representations to dynamic scenes does not inherently provide explicit surface correspondences across time. Achieving this task is inherently more challenging than reconstructing dynamic geometry with independent topology, as it requires establishing one-to-one mappings between surface points across time. Thus, similar to explicit representations, implicit representations alone remain insufficient to address the full problem. This motivates our approach of combining implicit and explicit elements within a unified framework that leverages their complementary strengths.

\subsection{3D Shape Correspondence and Parametric Models}
\label{sec:correspondence_methods}

Shape correspondence methods tackle the correspondence aspect of the problem: given per-frame 3D geometry, they find semantically corresponding points on two or more input shapes---a long-standing problem in computer graphics and vision~\cite{vanKaick2011,sahillioglu2020, zhuravlev2026non}. Our review focuses on recent works most related to ours. Shape correspondence approaches can be broadly put in two categories. First are deformation-based approaches that find correspondences between two shapes by aligning them in 3D with a deformation~\eg~\cite{Merrouche_2023_BMVC, groueix20183d, eisenberger2021neuromorph}. Most of these approaches regularize the space of possible deformations by enforcing local rigidity or local isometry. Second, are functional map (FM)-based approaches that model shape correspondence as finding a mapping between the coefficients of real descriptor functions expressed in the eigenfunctions of the Laplace-Beltrami operator (LBO) of the shapes~\eg~\cite{ovsjanikov2012functional, litany2017deep, cao2023unsupervised}. FM-based methods include both optimization-based and learning-based approaches and achieve state-of-the-art results for the 3D shape correspondence problem.

Independently acquired 3D shapes may contain topological artifacts, such as connections between close surface parts. This type of noise poses a significant challenge to both deformation-based approaches, as it invalidates the local rigidity and local isometry assumptions, and to FM-based methods, that require correct shape topology for the spectral decomposition. Some recent works have tackled this challenge \cite{bastianxie2024hybrid, roetzer2026fast}. For instance, hybrid FMs~\cite{bastianxie2024hybrid} augment the LBO eigenfunctions with extrinsic eigenfunctions to achieve better stability under topological artifacts.
Contrary to shape correspondence methods, we jointly reconstruct the 3D shape and establish correspondences; the motion observed across the frames informs a single canonical surface with persistent topology, from which dense correspondences follow by construction.

Other strategies, without assuming per-frame 3D reconstructions available, leverage the hypothesis of a pre-defined parametric shape model as common correspondence reference~\eg~\cite{von2018recovering, pons2017clothcap, alldieck2018detailed}. Examples include SMPL~\cite{loper2023smpl} for humans and SMAL~\cite{zuffi20173d} for animals. Other methods propose to build a parametric shape model from a dataset~\cite{palafox2021npms, palafox2022spams}. While this allows for temporal coherence and correspondence extraction by fitting to the same shape model, the model restricts the representation to a specific shape class and limits the expressivity of the reconstructions, leading to a loss of detail. In contrast, our approach captures high-frequency details and generalizes to different shape classes.

\begin{figure*}[t]
  \centering
  \includegraphics[width=\textwidth]{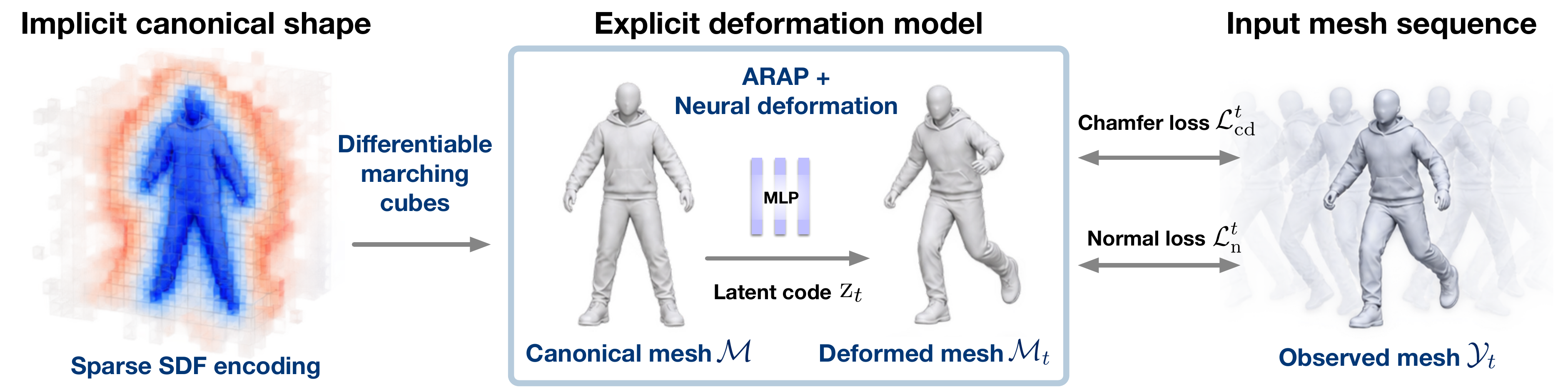}
  \vspace{-4mm}
  \caption{Overview of the method. The key idea is an implicit--explicit
representation, where high-fidelity geometry is represented implicitly without requiring a fixed template (left), while temporal correspondences are optimized using an explicit deformation model governed by ARAP (middle). The two representations are optimized jointly \wrt geometric distances to the input data (right).
}
  \label{fig:overview}
\end{figure*}

\subsection{Video-based Dynamic Reconstruction}
\label{sec:video_methods}

Video-based dynamic reconstruction methods tackle the problem from a different angle: instead of assuming per-frame 3D geometry, they recover a deforming 3D shape---and potentially temporal correspondences---from monocular or multi-view videos. This is a fundamental problem in computer vision that has received considerable study~\cite{yunus2024recent}. Existing approaches vary in the extent to which they recover explicit surface geometry and correspondences over time.

Neural Radiance Fields (NeRF)~\cite{mildenhall2021nerf} have become an influential representation for high-quality novel-view synthesis, initially demonstrating impressive results on static scenes. Dynamic extensions~\cite{pumarola2021d, park2021nerfies} introduce time-dependent deformation fields, typically mapping observations to a shared canonical space. However, recovering explicit surface geometry and establishing temporal surface correspondences remains largely unaddressed by these methods. In particular, the commonly employed \textit{backward} deformation fields do not explicitly enforce consistent correspondences between surface points across time. To recover explicit geometry, subsequent deformable neural fields~\cite{ebbed2026moangelo, johnson2023unbiased} incorporate SDFs, without solving the correspondence problem. Other works improve the efficiency of dynamic neural representations through compact spatio-temporal encodings, using voxel-based feature representations~\cite{liu2022devrf, fang2022fast} or factorized feature planes~\cite{cao2023hexplane, fridovich2023k}.

At the other end of the spectrum are methods based on 3D Gaussian Splatting~\cite{kerbl20233d}, which recover temporal correspondences without an explicit surface by tracking individual Gaussians over time~\cite{wu20244d, luiten2024dynamic}. Going one step further, recent approaches integrate an explicit surface model into the Gaussian representation, either through hybrid mesh–Gaussian representations~\cite{liu2025dynamic} or through planar 2D Gaussians representing the surface~\cite{zhang2025dynamic}. Despite these advances, the most challenging and still underexplored problem is to recover a temporally coherent surface that simultaneously preserves geometric fidelity and provides consistent correspondences while maintaining a single intrinsic surface topology. To the best of our knowledge, this problem has so far only been addressed by the recently proposed method DySurface~\cite{kim2026dysurface}, which combines Gaussian Splatting with implicit representations and a final mesh refinement stage. Since DySurface---as \our---returns a topologically consistent object, we compare to it experimentally.

%% file: 3_Method.tex
\section{Method}

Given a sequence of target meshes $\{\targetmesh{t}\}_{t=1}^{T}$ over $T$ frames, which may contain topological artifacts, \our reconstructs a single deforming high-fidelity mesh $\templatemesh$ with persistent topology, whose geometry is optimized to explain all observations.

Fig.~\ref{fig:overview} provides a visual overview of the method. We address two fundamental challenges in 4D reconstruction: (a) recovering high-fidelity dynamic geometry, and (b) establishing dense temporal correspondences across frames. Existing approaches typically handle these tasks separately---implicit representations excel at geometry but struggle with correspondence extraction, while explicit deformation models provide correspondences but require a predefined template and often lack geometric fidelity. \our resolves this trade-off through a hybrid implicit--explicit representation trained end-to-end.

The core idea is to represent geometry and motion with separate components, while coupling them through a differentiable mesh extraction step so that both can be optimized jointly. Specifically, we represent the intrinsic geometry of the canonical shape as an SDF~$s$ defined over a sparse voxel grid~$\mathcal{G}$. This implicit representation offers two key benefits: it does not require a predefined template, allowing the topology to adapt during optimization, and enables the reconstruction of high-fidelity geometry.

However, the implicit representation alone cannot establish temporal correspondences. To address this, we introduce an explicit mesh deformation model: a network~$\defnet$ that warps a canonical mesh to each frame using a per-frame latent code~$\mathbf{z}_t$. As all frames are deformed from the same canonical mesh, the resulting dynamic reconstruction has persistent topology by construction, yielding dense cross-frame correspondences. Furthermore, the explicit mesh structure allows to regularize the deformation with ARAP constraints, encouraging locally rigid motion.

The two representations are coupled through a differentiable marching cubes step~\cite{wei2025neumanifold, liao2018deep, remelli2020meshsdf} that extracts the canonical mesh from the SDF at every iteration. The SDF values, the network weights of~$\defnet$, and the latent codes are then jointly optimized against the target mesh sequence using a combination of geometric and correspondence-based loss terms (Sec.~\ref{sec:optimization}). Optimization proceeds coarse-to-fine: the voxel grid is initialized at low resolution and periodically refined, while a dynamic allocation strategy grows and prunes voxels within a narrow band around the zero level set to maintain sparsity. The final output is a canonical shape that explains all observed frames, producing a temporally coherent 4D reconstruction.

\subsection{High-fidelity geometry}

Our method aims to capture high-fidelity 3D geometry while supporting both implicit and explicit representations. We achieve this by representing the canonical geometry as an SDF~$s$, from which a canonical mesh $\templatemesh = (\{\vertex{i}\}_{i=1}^{\numvertices},\, \faces)$ is extracted via differentiable marching cubes at each iteration.

In particular, given the Gaussian-smoothed SDF field~$\tilde{s}$, vertices $\mathbf{v}$ are placed on surface-crossing cube edges between two grid points $\mathbf{c}_1$ and $\mathbf{c}_2$ using linear interpolation with parameter $\alpha$:
\begin{equation}
  \mcvertex
  = \cubevert{1} + \mcparam\,(\cubevert{2} - \cubevert{1}),
  \label{eq:mc}
\end{equation}
\begin{equation}
  \mcparam =
  \frac{-\smoothedsdf(\cubevert{1})}
       {\smoothedsdf(\cubevert{2}) - \smoothedsdf(\cubevert{1})}
  \in [0,1],
  \label{eq:mc-alpha}
\end{equation}
which makes the extracted geometry differentiable \wrt the voxel SDF values. This differentiability allows surface losses computed on the mesh to propagate gradients back into the implicit field. A key advantage of this approach is that different topologies can be explored during optimization, allowing the output topology to adapt to the observations without requiring a predefined template.

\subsection{Dense correspondences}

The extracted canonical mesh serves as the basis for an explicit mesh deformation model. The deformation is implemented as a frame-conditioned MLP $\defnet$ that warps the canonical mesh $\mathcal{M}$ using a per-frame latent code $\latentcode{t} \in \mathbb{R}^{\latentdim}$:
\begin{equation}
\begin{aligned}
  \deformedvertex{i}{t}
  &= \vertex{i} + \defnet\big(\posenc(\vertex{i}),\, \latentcode{t}\big), \\
  \posenc(\mathbf{x})
  &= \big(\mathbf{x},\,
    \sin(2^{k}\mathbf{x}),\, \cos(2^{k}\mathbf{x})\big)_{k=0}^{\numfreqs-1},
\end{aligned}
\label{eq:deformation}
\end{equation}
where $\posenc$ is a sinusoidal positional encoding.

The key advantage of this formulation is that all resulting per-frame meshes $\deformedmesh{t}$ share the same mesh connectivity $\mathcal{F}$ by construction; since every deformed mesh is derived from the same canonical mesh, the topology of the dynamic 3D reconstruction is persistent, and dense correspondences across time are obtained as a natural byproduct.

\subsection{Optimization}
\label{sec:optimization}

Optimizing the full pipeline requires disentangling geometry from deformation, which are inherently inter-dependent. This is particularly challenging when observations include topology changes. We address this by jointly optimizing the SDF values~$s$, the weights of~$\defnet$, and the latent codes, combining geometric and correspondence-based terms in a single objective:

\begin{equation}
    \loss = \geomloss + \dynamicloss.
\end{equation}

The geometric loss $\geomloss$ is composed of
\begin{equation}
    \geomloss = \sum_{t=1}^{\numframes} \left( \chamferweight \chamferloss
      + \normalweight \normalloss \right) + \eikonalweight \eikonalloss,
\end{equation}
where $\chamferloss$ and $\normalloss$ are bidirectional Chamfer distance and normal alignment losses between the optimized and target shape, and Eikonal loss $\eikonalloss$ constrains the SDF gradients.

The correspondence loss $\dynamicloss$ optimizes the dynamic components as
\begin{equation}
    \dynamicloss = \sum_{t=1}^{\numframes} \left( \arapweight \araploss \right)
    + \temporalweight \temporalloss + \latentweight \latentloss,
\end{equation}
where $\araploss$ encourages locally-rigid deformation from the canonical mesh to each deformed mesh, $\temporalloss$ enforces temporal smoothness, and $\latentloss$ regularizes the latent space.

We now detail each loss term. The Chamfer loss encourages the reconstructed and target meshes to be close using a point-to-surface distance:
{\small
\begin{equation}
\chamferloss
= \frac{1}{|\defpoints{t}|} \sum_{\mathbf{p} \in \defpoints{t}}
\ptdist{\mathbf{p}}{\targetmesh{t}}^2
+ \frac{1}{|\tgtpoints{t}|} \sum_{\mathbf{q} \in \tgtpoints{t}}
\ptdist{\mathbf{q}}{\deformedmesh{t}}^2.
\label{eq:chamfer}
\end{equation}
}
Here, $\defpoints{t}$ and $\tgtpoints{t}$ denote point sets sampled uniformly on the deformed mesh $\deformedmesh{t}$ and the target mesh $\targetmesh{t}$, respectively, and $\ptdist{\cdot}{\cdot}$ is the point-to-surface distance computed using the BVH implementation from \cite{Karras:2012:MPC:2383795.2383801}.

The normal loss measures alignment between surface normals as
\begin{align}
\normalloss
&= \frac{1}{|\defpoints{t}|} \sum_{\mathbf{p} \in \defpoints{t}}
\left(1 - \surfnormal{\mathbf{p}} \cdot
\surfnormal{\corr{\mathbf{p}}}\right)\nonumber\\
&\quad+ \frac{1}{|\tgtpoints{t}|} \sum_{\mathbf{q} \in \tgtpoints{t}}
\left(1 - \surfnormal{\mathbf{q}} \cdot
\surfnormal{\corr{\mathbf{q}}}\right),
\label{eq:normal}
\end{align}
where $\mathbf{p}$ and $\mathbf{q}$ are sampled points on the deformed and target mesh, respectively, $\corr{\mathbf{p}}$ and $\corr{\mathbf{q}}$ are their closest points on the target and deformed mesh, respectively, and $\surfnormal{}$ denotes the normal of a point.

The Eikonal loss constrains the SDF gradient to unit norm:
\begin{equation}
  \eikonalloss
  = \frac{1}{|\grid|}
  \sum_{\mathbf{x} \in \grid}
  \big(\|\sdfgrad{\mathbf{x}}\|^2 - 1\big)^2,
  \label{eq:eikonal}
\end{equation}
where $\mathcal{G}$ is the sparse voxel grid. We use central finite differences on the discrete grid to approximate the gradients.

The correspondence loss combines ARAP regularization with latent-space and temporal smoothness terms. The ARAP loss encourages locally rigid deformation
\begin{equation}
  \araploss
  = \sum_{(i,j) \in \edges}
  \Big\|
    \big(\deformedvertex{i}{t} - \deformedvertex{j}{t}\big)
    - \tfrac{1}{2}\big(\rotation{i} + \rotation{j}\big)
      \big(\vertex{i} - \vertex{j}\big)
  \Big\|_2^2
  \label{eq:arap}
\end{equation}
given the per-vertex best-fit rotation $\rotation{}$, and additionally penalizes deviation of deformed vertices from their canonical positions (adopted from~\cite{eisenberger2021neuromorph}). The correspondences are further regularized by a temporal smoothness loss $\temporalloss$, which penalizes the discrete acceleration of vertex trajectories via second-order finite differences, and a latent regularization
\begin{equation}
  \latentloss
  = \frac{1}{\numframes\,\latentdim}
  \sum_{t=1}^{\numframes}
  \|\latentcode{t}\|_2^2.
  \label{eq:latent}
\end{equation}
Optimizing $\loss$ requires solving a high-dimensional problem prone to local minima. To address this, our method proceeds in a coarse-to-fine manner using the efficient sparse voxel grid implementation described in Sec.~\ref{sec:sparse_grid}.

\subsection{Sparse voxel grid}
\label{sec:sparse_grid}

Storing the canonical SDF over a dense volume poses two key challenges. First, achieving high geometric detail with a dense representation is computationally infeasible. Second, using small voxel sizes from the start would degrade convergence and impede topology adaptation in early optimization stages.

To address these challenges, we represent the SDF on a sparse voxel grid~$\grid$ of spacing~$\Delta$, and repeatedly upscale the grid for increased resolution. For memory efficiency, we maintain only a narrow band~$|s(\mathbf{x})| \le \tau$ around the surface.

The grid is stored as three aligned tensors: voxel coordinates, their flattened indices, and the SDF values of active voxels, where the flattened index is the row-major linear index of the voxel in the corresponding dense volume. Voxels are kept sorted by their flattened indices, such that point queries reduce to an $O(\log N)$ binary search for $N$ active voxels. All neighborhood operations---including Gaussian smoothing, gradient estimation, and marching cubes---are performed using batched, parallel data retrieval over the sparse structure without dense intermediates. Memory and compute therefore scale with the number of active voxels rather than the volume of the bounding region, enabling efficient processing at high resolution. The SDF is initialized from $\targetmesh{0}$ as
$s(\mathbf{x}) = \sigma(\mathbf{x}) \min_{\mathbf{q} \in \targetmesh{0}}
\|\mathbf{x} - \mathbf{q}\|_2$, with the sign $\sigma(\mathbf{x}) \in
\{-1, +1\}$ given by occupancy.

The band is maintained dynamically during optimization: voxels whose SDF exceeds a specified threshold are pruned, while new voxels are added when boundary voxels fall below a given SDF value.

For improved convergence, the grid is refined coarse-to-fine: at specified iterations, the resolution is increased by splitting each voxel into $2^3$ subvoxels and trilinearly interpolating the field. This keeps early iterations cheap while allowing finer details to emerge in later stages.

%% file: 4_Experiments.tex
\section{Experiments}

We evaluate \our experimentally and compare to strong baselines in two settings: first, we compare to existing correspondence methods, using 3D meshes as input; second, we compare to reconstruction methods, using synchronized multi-view video sequences as input.

\subsection{Implementation details}

In case that synchronized multi-view 2D video sequences are available as input, we first apply a state-of-the-art static 3D reconstruction method independently per frame~\cite{toussaint2025probesdf}. If applicable, the resulting meshes are subsequently processed individually to produce watertight, decimated meshes.

The pipeline is trained using an Adam optimizer~\cite{kingma2014adam}, using gradient clipping with a maximum norm of 10. We linearly decay the learning rate, with the initial and final learning rates given as hyperparameters. At the coarsest level of detail, we use the full dense grid, while at higher levels we introduce the sparsity. The grid update---adding and deleting voxels based on SDF values---is performed every 20 iterations. An optional warmup strategy can be applied, where frames are added successively, with their latent codes being initialized from the previous optimized frame, while keeping the learning rate constant. If specified, the number of optimized frames can be limited at the highest level of detail by randomly sampling $S$ frames in each iteration. For this stage, we disable the temporal consistency loss, as it relies on the full temporal sequence.

All experiments are conducted on an NVIDIA RTX A6000 GPU. Depending on the sequence, the runtime varies between 30 minutes and 2h. Hyperparameters include the number of iterations at each level of detail, learning rates for SDF and deformation parameters, initial voxel grid resolution, the weights $\chamferweight$, $\eikonalweight$, $\normalweight$, $\arapweight$, $\temporalweight$ and $\latentweight$, dimensionality of latent codes, number and size of hidden layers in the deformation MLP, number of frequencies in the positional encoding, and warmup scheduling.
Details on hyperparameters are provided in Appendix \ref{sec:hyperparameter_configuration}.

\subsection{Experimental setup}

This section defines the error measures used to quantitatively evaluate the results.

\vspace{0.2cm}
\noindent\textbf{Per-frame geometry.} 
First, we compute the bidirectional point-to-surface Chamfer distance to evaluate the fidelity of the geometry of frame-wise shapes. 

\vspace{0.2cm}
\noindent\textbf{Correspondence metric.}

We evaluate correspondences against a fixed reference frame: for
every frame $t \in \{2, \dots, T\}$, we consider the mapping
$\Pi_{t \to 1}: \targetmesh{t} \rightarrow \targetmesh{1}$ from frame $t$
to the first frame. This choice was made to ensure comparability with the correspondence baselines, which define their mappings toward a fixed reference shape. For each
frame $t$, a set of surface points on the
reconstruction is carried to the first frame by the method's
correspondence formulation. Each point is anchored on the ground truth  mesh of the same frame via a closest-point query and transferred to the ground truth first frame, yielding the reference position. We then compute the error
as the mean Euclidean distance between the mapped points and their
reference positions, averaged over points and over frames $t \geq 2$. Details on how we process methods that represent reconstruction and correspondences separately, are provided in Appendix \ref{sec:details_corr_metric}.

Another challenge is establishing ground-truth correspondences for datasets captured with multi-view acquisition systems. We construct a reference solution from low-resolution decimated meshes against which the estimated correspondences are evaluated. First, we manually select a reference frame whose geometry best captures the underlying object without topological artifacts. Starting from this frame, we progressively estimate per-vertex deformations both forward and backward, by optimizing a deformation from the reference frame using the point-to-surface Chamfer distance and ARAP energy to observed shapes as fitting objective. 

\vspace{0.2cm}
\noindent\textbf{Topology.} 
To evaluate the persistence of topology, we report the minimum and maximum number of connected components $\textit{C}_{\min}$ and $\textit{C}_{\max}$ in the geometry across all frames.

\subsection{Datasets}

\noindent\textbf{Synthetic dataset.} We evaluate our method on a modified version of the DG-Mesh dataset~\cite{liu2025dynamic}, which contains renderings of synthetic, deforming objects. Since the original dataset is monocular and densely sampled in time, we create multi-view renderings of a temporally downscaled version. We refer to this dataset as \emph{mv-DG-Mesh}. All resulting sequences contain 40 frames and cover the full length of the original, dense sequences. The underlying meshes have consistent topology and therefore directly allow for correspondence evaluation. Details are provided in Appendix \ref{sec:construction_dgmesh}.

\vspace{0.2cm}
\noindent\textbf{Captured datasets.} We run our method on sequences of 4DHumanOutfit~\cite{armando20234dhumanoutfit}, a collection of human motion sequences in various outfits, captured with a multi-camera setup. Further, we show experiments on sequences of 4D-DRESS~\cite{wang20244d}, a dataset containing motion sequences of humans and corresponding mesh reconstructions. Sequences contain between $30$ and $51$ frames.

\subsection{Comparison to correspondence methods}

We apply \our to a sequence of 3D input meshes, and compare the resulting correspondence quality against correspondence methods. For the synthetic dataset \textit{mv-DG-Mesh}, whose ground truth meshes contain disconnected components, we use per-frame reconstructions obtained from multi-view videos using ProbeSDF \cite{toussaint2025probesdf} as input.

The competing correspondence methods include recent ones that evaluate on topologically noisy data in their experimental setup, namely FM-based methods ULRSSM~\cite{cao2023unsupervised}
and Hybrid Functional Maps~\cite{bastianxie2024hybrid}.
We run them on pairwise frames where $t = 1$ is always the reference frame.
Due to computational limitations, we use decimated low-resolution meshes of approximately 3000 vertices for these methods. The decimated meshes are normalized according to the given preprocessing protocol. For the synthetic dataset we use the models trained on DT4D~\cite{li20214dcomplete}; for the captured datasets we use the models trained on FAUST~\cite{bogo2014faust}.

\begin{table}[t]
    \centering
    \caption{Quantitative comparisons to correspondence methods on two datasets. The best method is \textbf{highlighted}. \our achieves consistently better results on all sequences including the ones containing topological artifacts.}
    \label{tab:correspondence_results}
    \small
    \setlength{\tabcolsep}{4pt}
    \renewcommand{\arraystretch}{0.85}

    \begin{tabular*}{\columnwidth}
        {@{\extracolsep{\fill}}lccc@{}}
        \toprule
        Experiment
        & ULRSSM
        & Hybrid FMaps
        & \our \\
        \midrule
        \multicolumn{4}{c}{\textbf{4DHumanOutfit dataset}} \\
        \midrule
        ada-tig-hop & 0.061 & 0.048 & \textbf{0.018} \\
        bob-jea-boxe & 0.091 & 0.046 & \textbf{0.012} \\
        kim-jea-dance & 0.105 & 0.150 & \textbf{0.012} \\
        \textit{Average} & 0.086 & 0.082 & \textbf{0.014} \\
        \midrule
        \multicolumn{4}{c}{\textbf{mv-DG-Mesh dataset}} \\
        \midrule
        beagle & 0.136 & 0.109 & \textbf{0.017} \\
        bird & 0.294 & 0.291 & \textbf{0.023} \\
        duck & 0.164 & 0.151 & \textbf{0.017} \\
        horse & 0.183 & 0.172 & \textbf{0.033} \\
        girlwalk & 0.124 & 0.092 & \textbf{0.009} \\
        \textit{Average} & 0.180 & 0.163 & \textbf{0.020} \\
        \midrule
        \bottomrule
    \end{tabular*}
\end{table}

\begin{figure}
    \centering
    \includegraphics[width=\columnwidth]{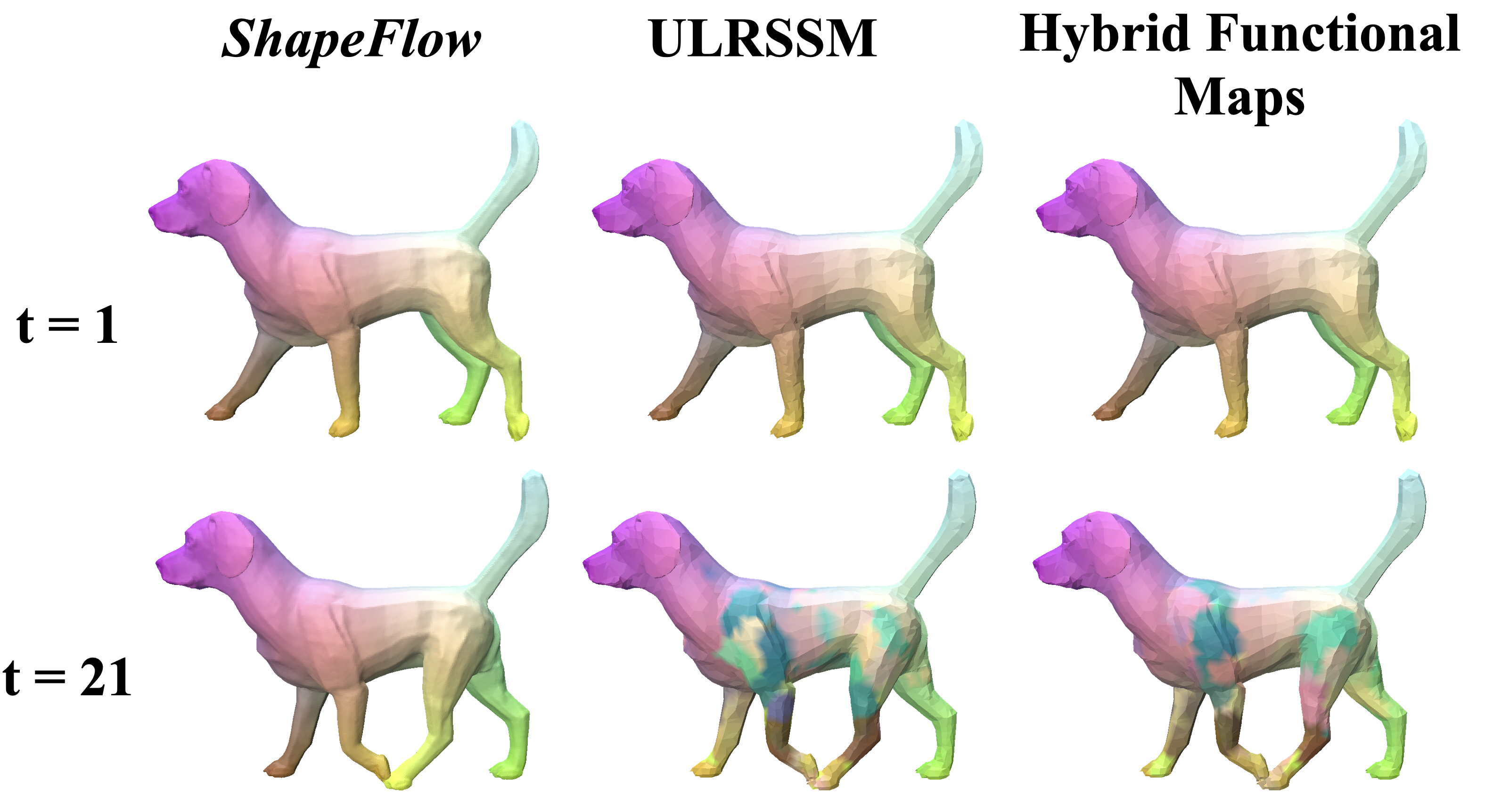}
    \caption{Qualitative comparison to correspondence methods. Frame $t=1$ is color coded and colors are transferred according to computed correspondences by each method. Note that \our leads to consistent correspondences in spite of the legs merging, while other methods do not.}
    \label{fig:beagle}
\end{figure}

Table~\ref{tab:correspondence_results} provides quantitative results of correspondences. \our achieves the best results consistently across all datasets. In contrast to the competing methods, which operate on pairwise shapes, our method jointly optimizes the full temporal sequence, and is therefore stable under large motion and topology changes in the observations. Fig.~\ref{fig:beagle} shows a challenging example, in which \our demonstrates superior robustness to topology changes.

\subsection{Comparison to reconstruction methods}

\begin{figure}
    \centering
    \includegraphics[width=\columnwidth]{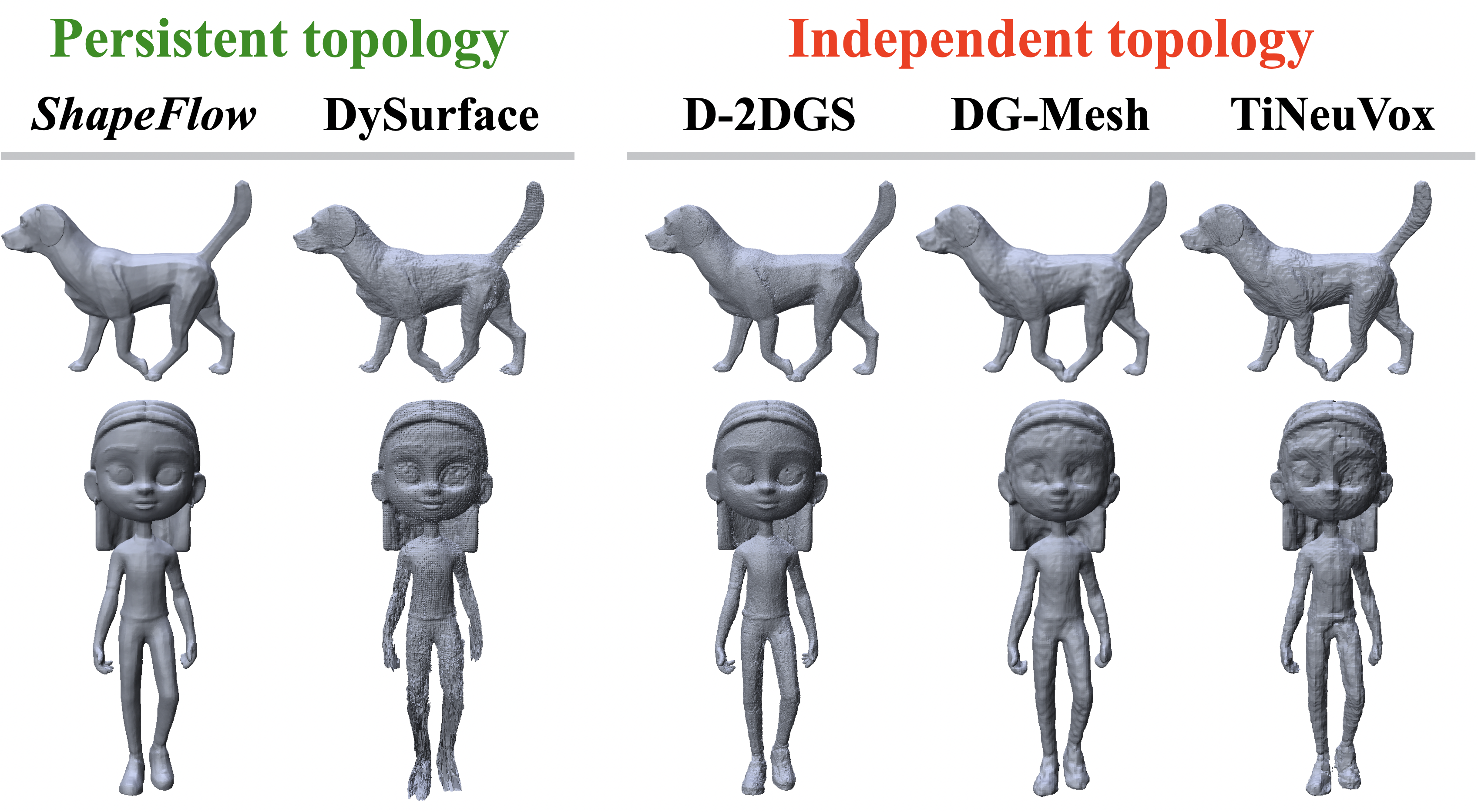}
    \caption{Qualitative comparison with video-based dynamic reconstruction methods including ones with persistent and independent per-frame topology on examples of the \textit{mv-DG-Mesh} dataset.
    }
    \label{fig:reconstruction}
\end{figure}

\begin{table*}[t]
    \centering
    \caption{Comparison with video-based dynamic reconstruction methods on the \textit{mv-DG-Mesh} dataset. We report Chamfer distance, correspondence metric, and minimum and maximum number of connected components of frame-wise geometries. We highlight the \textbf{best method with persistent topology}, and the \underline{globally best} method. Note that only DySurface and our method ensure persistent topology.}
    \label{tab:reconstruction_results}
    \small
    \setlength{\tabcolsep}{5pt}
    \renewcommand{\arraystretch}{0.95}

    \resizebox{\textwidth}{!}{%
    \begin{tabular}{c|c|cccc|cccc|cccc}
        \toprule
        & & \multicolumn{4}{c|}{Beagle}
          & \multicolumn{4}{c|}{Bird}
          & \multicolumn{4}{c}{Duck} \\
        \cmidrule(lr){3-6}
        \cmidrule(lr){7-10}
        \cmidrule(lr){11-14}
        Method & Persistent Topology
        & CD ($\times 10^{-2}$) $\downarrow$ & Corr. $\downarrow$ & $\textit{C}_{\min}$ & $\textit{C}_{\max}$
        & CD ($\times 10^{-2}$) $\downarrow$ & Corr. $\downarrow$ & $\textit{C}_{\min}$ & $\textit{C}_{\max}$
        & CD ($\times 10^{-2}$) $\downarrow$ & Corr. $\downarrow$ & $\textit{C}_{\min}$ & $\textit{C}_{\max}$ \\
        \midrule
        TiNeuVox & \no & 0.055 & \no & 7 & 28 & 0.271 & \no & 26 & 81 & 0.278 & \no & 8 & 21 \\
        DG-Mesh & \no & 0.013 & 0.018 & 1 & 2 & 0.018 & 0.028 & 1 & 11 & 0.001 & \underline{0.005} & 1 & 2 \\
        D-2DGS & \no & \underline{0.010} & \underline{0.013} & 39 & 102 & \underline{0.006} & 0.029 & 88 & 119 & 0.012 & 0.012 & 354 & 421 \\
        \midrule
        DySurface & \yes & 0.015 & 0.049 & 3 & 3 & 0.019 & 0.114 & 17 & 17 & 0.003 & \textbf{0.007} & 2 & 2 \\
        \our & \yes & \textbf{0.012} & \textbf{0.017} & 1 & 1 & \textbf{0.007} & \underline{\textbf{0.023}} & 1 & 1 & \underline{\textbf{0.001}} & 0.017 & 2 & 2 \\
        \midrule
        \midrule
        & & \multicolumn{4}{c|}{Horse}
          & \multicolumn{4}{c|}{Girlwalk}
          & \multicolumn{4}{c}{\textit{Average}} \\
        \cmidrule(lr){3-6}
        \cmidrule(lr){7-10}
        \cmidrule(lr){11-14}
        Method & Persistent Topology
        & CD ($\times 10^{-2}$) $\downarrow$ & Corr. $\downarrow$ & $\textit{C}_{\min}$ & $\textit{C}_{\max}$
        & CD ($\times 10^{-2}$) $\downarrow$ & Corr. $\downarrow$ & $\textit{C}_{\min}$ & $\textit{C}_{\max}$
        & \multicolumn{2}{|c}{CD ($\times 10^{-2}$) $\downarrow$} & \multicolumn{2}{c}{Corr. $\downarrow$} \\
        \midrule
        TiNeuVox & \no & 3.678 & \no & 26 & 67 & 0.072 & \no & 7 & 20 & \multicolumn{2}{|c}{0.871} & \multicolumn{2}{c}{\no} \\
        DG-Mesh & \no & 0.017 & \underline{0.028} & 1 & 2 & 0.076 & 0.013 & 1 & 2 & \multicolumn{2}{|c}{0.025} & \multicolumn{2}{c}{\underline{0.018}} \\
        D-2DGS & \no & \underline{0.012} & 0.032 & 172 & 275 & 0.048 & 0.060 & 15 & 32 & \multicolumn{2}{|c}{\underline{0.018}} & \multicolumn{2}{c}{0.029} \\
        \midrule
        DySurface & \yes & 0.058 & 0.208 & 6 & 6 & \underline{\textbf{0.044}} & 0.044 & 3 & 3 & \multicolumn{2}{|c}{0.028} & \multicolumn{2}{c}{0.085} \\
        \our & \yes & \textbf{0.013} & \textbf{0.033} & 1 & 1 & 0.056 & \underline{\textbf{0.009}} & 1 & 1 & \multicolumn{2}{|c}{\textbf{0.018}} & \multicolumn{2}{c}{\textbf{0.020}} \\
        \bottomrule
    \end{tabular}%
    }
\end{table*}

We compare \our to methods that reconstruct dynamic 3D shapes from synchronized multi-view videos. To enable running \our on this type of input, we first apply per-frame reconstruction with ProbeSDF \cite{toussaint2025probesdf}, followed by our regular pipeline.

The competing baselines were chosen to cover recent methods using different representations with strong performances. TiNeuVox~\cite{fang2022fast} achieves fast optimization through the use of time-aware voxel features, DG-Mesh uses a hybrid mesh-Gaussian representation~\cite{liu2025dynamic}, D-2DGS represents the surface using dynamic 2D Gaussians~\cite{zhang2025dynamic}, and DySurface combines Gaussians and implicit functions~\cite{kim2026dysurface}. TiNeuVox does not recover correspondences, while DG-Mesh and D-2DGS define correspondences through the moving Gaussians. Note that only DySurface outputs a persistent topology and therefore naturally comes with correspondences. Due to computational limitations, we downsample the images for TiNeuVox and DySurface by a factor of 2 in width in height.

Table~\ref{tab:reconstruction_results} evaluates the final geometric and correspondence quality, and Fig.~\ref{fig:reconstruction} shows visual results of two examples. Among the methods that produce a persistent topology over time, \our has the best performance for both geometric and correspondence quality. Of the remaining methods, D-2DGS excels at geometric accuracy, while producing a large number of disconnected components. DG-Mesh suffers from a lack of geometric detail in some sequences. DySurface offers the advantage of persistent topology, but achieves lower reconstruction and correspondence quality. Overall, ours is the only method that provides competitive accuracy while ensuring persistent topology over time. Further qualitative results of \our are provided in Fig.~\ref{fig:teaser}.

\subsection{Ablation study}
Table \ref{tab:ablation_results} demonstrates the benefits of the ARAP loss and warmup strategy on the 4D-DRESS dataset by removing each one individually. Both components have a substantial positive impact, particularly on the correspondence metric.

\begin{table}[t]
    \centering
    \caption{Ablation study on 3 sequences of the 4D-DRESS dataset.}
    \label{tab:ablation_results}
    \small
    \setlength{\tabcolsep}{8pt}
    \renewcommand{\arraystretch}{0.85}

    \begin{tabular}{l|cc}
        \toprule
        Variant & Corr. $\downarrow$ & CD ($\times 10^{-3}$) $\downarrow$ \\
        \midrule
        Full & \textbf{0.024} & \textbf{0.017} \\
        w/o ARAP & 0.037 & 0.017 \\
        w/o warm-up & 0.036 & 0.029 \\
        \bottomrule
    \end{tabular}
\end{table}

\subsection{Limitations}

The performance of \our can degrade with strong topology changes that include large surface areas. Further, the marching cubes formulation is only piece-wise differentiable, and the ARAP loss computed on the surface is tied to the current geometry estimation. Handling complex topology changes and integrating an appearance model into the optimization will be subject of future work.

%% file: 5_Conclusions.tex
\section{Conclusions}
We presented \our, a method that reconstructs a topologically consistent deforming mesh from temporal observations. \our is based on a hybrid implicit--explicit representation, enabling to simultaneously recover a high-fidelity surface and its deformation over time. Representing the canonical implicit shape on a sparse voxel grid allows for efficient optimization in a coarse-to-fine manner. Experiments demonstrate that \our shows competitive performance compared to both correspondence methods and dynamic reconstruction methods, while offering the advantage of recovering a persistent topology.

\section{LLM Usage Statement}
During the preparation of this work, we used open-weight large language models (LLMs) as well as Claude and ChatGPT to assist with writing and coding. They were used to suggest phrasings, text structure and illustration rendering improvements, Figure 2 schematic illustrations, as well as supporting code generation and maintenance. All such improvements were reviewed and verified by authors. All technical content, ideas, and results were generated by the authors.

\section*{Acknowledgements}

This work was partially supported by French government funding managed by the National Research Agency under the
Investments for the Future program (PIA) grant ANR-
21-ESRE-0030 (CONTINUUM).

We thank Briac Toussaint for valuable discussions and input. We are also grateful to Edmond Boyer and Felix Küper for providing helpful feedback and suggestions. We thank Gautier Marçon for providing the preprocessing code. Finally, we are thankful to Isabella Liu for providing the original code for generating the monocular DG-Mesh dataset, which we adapted to generate the multi-view dataset used in this work.

%% file: X_suppl.tex
\clearpage
\setcounter{page}{1}
\appendix

\section{Hyperparameter configuration}
\label{sec:hyperparameter_configuration}
Hyperparameters of \our are set per dataset and are listed in Table \ref{tab:supp-hyperparameters}. For all datasets, the number of surface points sampled on both the reconstructed and target mesh per frame is set to $10^5$. The standard deviation of the 3D Gaussian convolution (applied to the SDF before marching cubes) is set to $0.5$ voxel sizes for all datasets, using a $3{\times}3{\times}3$ kernel.

\section{Construction of the dataset \textbf{\textit{mv-DG-Mesh}}}
\label{sec:construction_dgmesh}
To run \our on a synthetic, multi-view dataset for which ground truth meshes are available, we create a modified version of the DG-Mesh dataset \cite{liu2025dynamic}. We consider 5 of the 6 sequences by choosing the ones with nearly isometric motion. The original dataset consists of densely sampled monocular sequences with a varying camera viewpoint. We generate multi-view renderings of 40 fixed cameras distributed on a sphere around the object, keeping the viewpoints consistent across frames. While the original sequences contain 200 frames each, we render only every fifth frame, resulting in temporally downsampled sequences of 40 frames each. All images are rendered at a resolution of $800 \times 800$ pixels. The ground truth meshes have consistent mesh topology over time, enabling direct evaluation of temporal correspondences without additional processing.

\section{Details on the correspondence metric}
\label{sec:details_corr_metric}

The correspondence metric measures the temporal consistency of surface point tracking across frames. While a reconstruction may be geometrically accurate at each frame, correspondences can still be inconsistent over time. The correspondence metric isolates temporal consistency from geometric accuracy (measured separately by the Chamfer distance) by transferring points between frames for both the prediction and ground truth, then measuring the Euclidean distance between the mapped points in the reference frame.

Depending on the method, correspondences are defined in different ways. Some methods reconstruct mesh sequences with consistent connectivity. Some other methods rely on the motion of Gaussians over time. Finally, the shape correspondence methods recover point-to-point vertex mappings to a given reference frame, in our case the first frame. To enable a unified comparison across methods, the correspondence metric expresses all correspondence representations as sets of point pairs between two frames, computed for both the method's prediction and the ground truth. Since ULRSSM and Hybrid Functional Maps establish mappings from frame t to frame 1, we consistently use this frame pair for evaluation. This ensures a fair comparison, as all methods are evaluated on the same mappings.

\begin{table}[t]
\centering
\caption{Hyperparameters for each dataset. The warm-up phase is split into several steps, where each step adds a given number of frames to the optimization, specified in "warmup frames per step". Each step consists of a given number of iterations, denoted as "warmup iterations per step".}
\label{tab:supp-hyperparameters}
\footnotesize
\setlength{\tabcolsep}{3pt}
\begin{tabular*}{\columnwidth}{@{\extracolsep{\fill}}lccc@{}}
\toprule
 & 4DHO & 4D-DRESS & \textit{mv-DG-Mesh} \\
\midrule
Iterations                  & $1500$ & $800$  & $1200$ \\
Upscale at iterations       & $[200,700]$ & $[200,500]$ & $[400,800]$ \\
Warmup frames per step      & $5$    & $5$    & $5$ \\
Warmup iterations per step  & $50$   & $50$   & $200$ \\
\midrule
Learning rate               & $1\mathrm{e}^{-3}$ & $1\mathrm{e}^{-3}$ & $1\mathrm{e}^{-3}$ \\
Final learning rate         & $1\mathrm{e}^{-5}$ & $1\mathrm{e}^{-5}$ & $1\mathrm{e}^{-5}$ \\
$\lambda_{\text{chamfer}}$  & $1.0$  & $1.0$  & $1.0$ \\
$\lambda_{\text{normal}}$   & $0.01$ & $0.01$ & $0.01$ \\
$\lambda_{\text{arap}}$     & $1\mathrm{e}^{-3}$ & $1\mathrm{e}^{-3}$ & $1\mathrm{e}^{-4}$ \\
$\lambda_{\text{eikonal}}$  & $1\mathrm{e}^{-3}$ & $1\mathrm{e}^{-3}$ & $1\mathrm{e}^{-3}$ \\
$\lambda_{\text{temporal}}$ & $1\mathrm{e}^{-3}$ & $1\mathrm{e}^{-3}$ & $0$ \\
$\lambda_{\text{latent}}$   & $1\mathrm{e}^{-3}$ & $1\mathrm{e}^{-3}$ & $1\mathrm{e}^{-5}$ \\
\midrule
Initial grid resolution     & $0.032$ & $0.032$ & $0.032$ \\
Latent dim                  & $128$  & $128$  & $128$ \\
Hidden dim                  & $512$  & $512$  & $512$ \\
MLP depth                   & $4$    & $4$    & $4$ \\
PE freqs                    & $6$    & $6$    & $6$ \\
\bottomrule
\end{tabular*}
\end{table}

\paragraph{General formulation.}
For every frame $t \in \{2, \dots, T\}$ we consider the mapping
$\Pi_{t \to 1}: \targetmesh{t} \rightarrow \targetmesh{1}$. The metric is computed using the following steps:

\emph{(i) Extracting the predicted correspondences.} For each frame $t$ we select $N$ surface points $P_t = \{p_{1,t}, \dots, p_{N,t}\}$ of the reconstruction and obtain the corresponding surface points $\hat{P}_{t \to 1} = \{\hat{p}_{1,t \to 1}, \dots, \hat{p}_{N,t \to 1}\}$ in the reference frame, where $\hat{p}_{i,t \to 1} = \Pi_{t \to 1}(p_{i,t})$; the subscript $t \to 1$ indicates that the point originates from frame $t$ and has been transferred to the reference frame. How $P_t$ is chosen and how $\Pi_{t \to 1}$ is applied depends on the method's representation (see below).

\emph{(ii) Extracting the ground-truth correspondences.} Each point $p_{i,t} \in P_t$ is first projected onto the ground-truth mesh at frame $t$ using a closest-point query, yielding the surface point $p_{i,t}^{\mathrm{gt}}$. Its face index and barycentric coordinates are then used to retrieve the corresponding point on the reference-frame mesh (enabled by the consistent mesh topology over time), yielding the ground-truth reference point $p_{i,t \to 1}^{\mathrm{gt}}$; together these form the set $P_{t \to 1}^{\mathrm{gt}} = \{p_{1,t \to 1}^{\mathrm{gt}}, \dots, p_{N,t \to 1}^{\mathrm{gt}}\}$.

The per-frame error is the mean Euclidean distance between the points predicted by the method and their reference positions (Eq.~\ref{eq:correspondence_error}), with the final metric averaging over all evaluated frames (Eq.~\ref{eq:correspondence_error_final}):
\begin{equation}
\label{eq:correspondence_error}
e_t = \frac{1}{N} \sum_{i=1}^{N}
  \bigl\lVert \hat{p}_{i,t \to 1} - p_{i,t \to 1}^{\mathrm{gt}} \bigr\rVert_2 ,
\end{equation}
\begin{equation}
\label{eq:correspondence_error_final}
E = \frac{1}{T-1} \sum_{t=2}^{T} e_t .
\end{equation}

\paragraph{Processing of each mode.}
While stage~(ii) is identical for all methods, we differentiate between three modes for stage~(i), depending on the correspondence representation of the respective method:

\begin{itemize}
  \item \textbf{Temporally consistent topology.} The method recovers meshes with shared connectivity, which induces $\Pi_{t \to 1}$. We sample $N = 10^5$ points uniformly on the frame-$t$ mesh and transfer each to the reference frame.

  \item \textbf{Trajectories.} The method recovers per-frame geometry and a set of $N$ point trajectories. $P_t$ are the closest surface points of the trajectory points on the frame-$t$ mesh. $\Pi_{t \to 1}$ evaluates the same trajectory points in the reference frame and takes their closest surface points. The approximate range of $N$ lies between $10{,}000$ and $40{,}000$ for DG-Mesh and between $40{,}000$ and $100{,}000$ for D-2DGS.

  \item \textbf{Point-to-point maps.} $P_t$ are all $N$ vertices of the frame-$t$ mesh, and $\Pi_{t \to 1}$ is the method's mapping to the frame-$1$ vertices. The number of mesh vertices used for both ULRSSM and Hybrid Functional Maps is approximately $N=3000$.
\end{itemize}

Table \ref{tab:correspondence_modes} assigns each method one of the three modes and summarizes how surface correspondences are recovered.

\begin{table}[t]
  \centering
  \small
  \begin{tabular}{@{}p{0.22\linewidth}p{0.18\linewidth}p{0.5\linewidth}@{}}
    \toprule
    Method & Mode & Source of correspondences \\
    \midrule
    \our           & consistent topology & consistent mesh connectivity across frames \\
    \midrule
    ULRSSM         & point-to-point maps & per-frame vertex map: every vertex of frame $t$ is assigned a corresponding vertex in frame $1$ \\
    Hybrid Functional Maps  & point-to-point maps & per-frame vertex map, same as ULRSSM \\
    \midrule
    DG-Mesh        & trajectories & trajectories of 3D Gaussians, projected onto the mesh surface \\
    D-2DGS         & trajectories & trajectories of 2D Gaussians, projected onto the mesh surface \\
    DySurface      & consistent topology & consistent mesh connectivity across frames \\
    TiNeuVox       & - & no explicit correspondence modeling across time \\
    \bottomrule
  \end{tabular}
  \caption{Correspondence mode used to evaluate each method.}
  \label{tab:correspondence_modes}
\end{table}

\section{Sparse grid details}

\subsection{Runtime analysis}
Our optimization pipeline relies on a sparse grid representing the SDF in canonical space. We maintain only a narrow band~$|s(\mathbf{x})| \le \tau$ around the surface, where the truncation threshold $\tau$ is set to five times the voxel size (except for the coarsest resolution, where we use a dense grid). The sparse grid and its operations (such as convolution or gradient computation) are implemented in PyTorch and benefit from parallelization of local computations. In particular, each grid operation is divided into a) retrieving voxel values of the neighborhood of interest -- \eg a $3{\times}3{\times}3$ or $5{\times}5{\times}5$ window for convolution -- and b) aggregation of these values into the final target measure -- \eg the Gaussian weighted mean. Table \ref{tab:sparse-grid-runtime} shows the runtime of different spatial operations applied to the sparse grid, split into forward and backward pass. The marching cubes operation represents a special case, since the mesh vertices need to be assembled into one global mesh. Sec. \ref{sec:diff_mc} describes how we handle this case.

\subsection{Differentiable marching cubes implementation}
\label{sec:diff_mc}
The goal of the marching cubes implementation is to parallelize the per-cube computations, followed by assembling all mesh vertices into the final mesh. For this purpose, we make use of the classical marching cubes lookup tables \cite{10.1145/37402.37422}. First, we compute all cube configurations based on the sign of all 8 corners belonging to a cube. We then select only surface-crossing cubes, and compute the exact vertex positions using linear interpolation along the respective edges as described in Eq.~\ref{eq:mc}. Since vertices are shared across neighboring cubes, a naive implementation would create each vertex multiple times. To avoid this duplication, every edge is assigned only to the cube from whose lower corner it emanates. Consequently, every vertex is created by exactly one cube, and no global merging pass is required.

To assemble the final mesh, we need a global identification of vertices. We achieve this by assigning each vertex a unique 4-dimensional key consisting of the coordinates of its owner cube and the index of the edge it lies on. Keys are converted into a one-dimensional index and sorted, yielding a lookup table that maps keys to vertex indices. This formulation resembles that of the sparse 3D grid introduced in Sec.~\ref{sec:sparse_grid}, with 3D voxel coordinates replaced by 4D keys.

Then, triangles are created in parallel across cubes: each cube's configuration indexes the classical triangle table, which defines triangles as triplets of edge indices. Since these indices are local to the cube, we map each one to the key of the corresponding grid edge and retrieve the vertex index from the lookup table. Because a shared edge results in the same vertex for every adjacent cube, neighboring triangles automatically share vertices, yielding a globally consistent mesh.

The linear interpolation incorporates several safeguards for numerically stable and geometrically valid vertex placement. The denominator is clamped to a small magnitude while preserving its sign. For edges with nearly equal corner values, gradients are detached to prevent unstable gradient propagation. Finally, the interpolation parameter is clamped to $[0,1]$.

Further, whenever the voxel set of the grid changes, a completion pass force-allocates each missing corner of a surface-crossing cube, preventing holes in the mesh.

\begin{table}[t]
\centering
\caption{Runtime of the sparse-grid operations, measured on a static SDF at increasing resolution. Times are in milliseconds, averaged over repeated runs; forward (FW) and backward (BW) passes are reported separately.}
\label{tab:sparse-grid-runtime}
\scriptsize
\setlength{\tabcolsep}{2pt}
\begin{tabular*}{\columnwidth}{@{\extracolsep{\fill}}lcccccccc@{}}
\toprule
 & \multicolumn{2}{c}{Level 0} & \multicolumn{2}{c}{Level 1} & \multicolumn{2}{c}{Level 2} & \multicolumn{2}{c}{Level 3} \\
Operation & FW & BW & FW & BW & FW & BW & FW & BW \\
\midrule
Voxel size (m) & \multicolumn{2}{c}{0.032} & \multicolumn{2}{c}{0.016} & \multicolumn{2}{c}{0.008} & \multicolumn{2}{c}{0.004} \\
Num. voxels & \multicolumn{2}{c}{135,880} & \multicolumn{2}{c}{175,296} & \multicolumn{2}{c}{668,120} & \multicolumn{2}{c}{2,715,640} \\
\midrule
Convolution ($3{\times}3{\times}3$) & 4.56 & 3.72 & 5.72 & 4.57 & 20.7 & 14.6 & 82.8 & 59.3 \\
Convolution ($5{\times}5{\times}5$) & 18.4 & 13.0 & 24.4 & 16.8 & 91.4 & 64.5 & 372 & 265 \\
Gradient computation & 4.68 & 6.31 & 6.08 & 7.08 & 20.5 & 20.5 & 81.9 & 77.2 \\
Marching cubes & 11.0 & 8.30 & 12.6 & 9.35 & 30.8 & 22.7 & 108 & 82.9 \\
\bottomrule
\end{tabular*}
\end{table}

%% file: main.bib
@article{mildenhall2021nerf,
  author  = {Ben Mildenhall and Pratul P. Srinivasan and Matthew Tancik and
             Jonathan T. Barron and Ravi Ramamoorthi and Ren Ng},
  title   = {{NeRF}: Representing Scenes as Neural Radiance Fields for View Synthesis},
  journal = {Communications of the {ACM}},
  volume  = {65},
  number  = {1},
  pages   = {99--106},
  year    = {2022},
  note    = {doi:10.1145/3503250. Formerly arXiv:2003.08934},
  doi       = {10.1145/3503250}
}

@inproceedings{pumarola2021d,
  author    = {Albert Pumarola and Enric Corona and Gerard Pons-Moll and Francesc Moreno-Noguer},
  title     = {{D-NeRF}: Neural Radiance Fields for Dynamic Scenes},
  booktitle = {Proceedings of the IEEE/CVF Conference on Computer Vision and Pattern Recognition (CVPR)},
  doi       = {10.1109/CVPR46437.2021.01018},
  pages     = {10313--10322},
  year      = {2021}
}

@inproceedings{park2021nerfies,
  author    = {Keunhong Park and Utkarsh Sinha and Jonathan T. Barron and Sofien Bouaziz and
               Dan B. Goldman and Steven M. Seitz and Ricardo Martin-Brualla},
  title     = {{Nerfies}: Deformable Neural Radiance Fields},
  booktitle = {Proceedings of the IEEE/CVF International Conference on Computer Vision (ICCV)},
  doi       = {10.1109/ICCV48922.2021.00581},
  pages     = {5845--5854},
  year      = {2021}
}

@inproceedings{wang2021neus,
  author    = {Peng Wang and Lingjie Liu and Yuan Liu and Christian Theobalt and Taku Komura and Wenping Wang},
  title     = {{NeuS}: Learning Neural Implicit Surfaces by Volume Rendering for Multi-view Reconstruction},
  booktitle = {Advances in Neural Information Processing Systems (NeurIPS)},
  pages     = {27171--27183},
  year      = {2021},
  doi       = {10.48550/arXiv.2106.10689}
}

@article{lombardi2019neuralvolumes,
  author    = {Stephen Lombardi and Tomas Simon and Jason Saragih and Gabriel Schwartz and
               Andreas Lehrmann and Yaser Sheikh},
  title     = {Neural Volumes: Learning Dynamic Renderable Volumes from Images},
  journal   = {ACM Transactions on Graphics},
  volume    = {38},
  number    = {4},
  articleno = {65},
  pages     = {65:1--65:14},
  year      = {2019},
  note      = {doi:10.1145/3306346.3323020},
  doi       = {10.1145/3306346.3323020}
}

@inproceedings{OccupancyFlow,
  author    = {Michael Niemeyer and Lars Mescheder and Michael Oechsle and Andreas Geiger},
  title     = {Occupancy Flow: 4D Reconstruction by Learning Particle Dynamics},
  booktitle = {Proceedings of the IEEE/CVF International Conference on Computer Vision (ICCV)},
  pages     = {5378--5388},
  year      = {2019},
  note      = {doi:10.1109/ICCV.2019.00548},
  doi       = {10.1109/ICCV.2019.00548}
}

@inproceedings{li20214dcomplete,
  author    = {Yang Li and Hikari Takehara and Takafumi Taketomi and Bo Zheng and Matthias Nie{\ss}ner},
  title     = {{4DComplete}: Non-Rigid Motion Estimation Beyond the Observable Surface},
  booktitle = {Proceedings of the IEEE/CVF International Conference on Computer Vision (ICCV)},
  pages     = {12686--12696},
  year      = {2021},
  note      = {doi:10.1109/ICCV48922.2021.01247. Introduces the DeformingThings4D (DT4D) dataset},
  doi       = {10.1109/ICCV48922.2021.01247}
}

@inproceedings{liu2022devrf,
  author    = {Jia-Wei Liu and Yan-Pei Cao and Weijia Mao and Wenqiao Zhang and David Junhao Zhang and
               Jussi Keppo and Ying Shan and Xiaohu Qie and Mike Zheng Shou},
  title     = {{DeVRF}: Fast Deformable Voxel Radiance Fields for Dynamic Scenes},
  booktitle = {Advances in Neural Information Processing Systems (NeurIPS)},
  pages     = {36762--36775},
  year      = {2022},
  doi       = {10.52202/068431-2664}
}

@inproceedings{fang2022fast,
  author    = {Jiemin Fang and Taoran Yi and Xinggang Wang and Lingxi Xie and Xiaopeng Zhang and
               Wenyu Liu and Matthias Nie{\ss}ner and Qi Tian},
  title     = {Fast Dynamic Radiance Fields with Time-Aware Neural Voxels},
  booktitle = {Proceedings of SIGGRAPH Asia 2022 Conference Papers},
  articleno = {11},
  pages     = {11:1--11:9},
  year      = {2022},
  note      = {doi:10.1145/3550469.3555383},
  doi       = {10.1145/3550469.3555383}
}

@inproceedings{cao2023hexplane,
  author    = {Ang Cao and Justin Johnson},
  title     = {{HexPlane}: A Fast Representation for Dynamic Scenes},
  booktitle = {Proceedings of the IEEE/CVF Conference on Computer Vision and Pattern Recognition (CVPR)},
  doi       = {10.1109/CVPR52729.2023.00021},
  pages     = {130--141},
  year      = {2023}
}

@inproceedings{fridovich2023k,
  author    = {Sara Fridovich-Keil and Giacomo Meanti and Frederik Rahb{\ae}k Warburg and
               Benjamin Recht and Angjoo Kanazawa},
  title     = {{K-Planes}: Explicit Radiance Fields in Space, Time, and Appearance},
  booktitle = {Proceedings of the IEEE/CVF Conference on Computer Vision and Pattern Recognition (CVPR)},
  pages     = {12479--12488},
  year      = {2023},
  doi       = {10.1109/CVPR52729.2023.01201}
}

@inproceedings{shao2023tensor4d,
  author    = {Ruizhi Shao and Zerong Zheng and Hanzhang Tu and Boning Liu and Hongwen Zhang and Yebin Liu},
  title     = {{Tensor4D}: Efficient Neural 4D Decomposition for High-Fidelity Dynamic Reconstruction and Rendering},
  booktitle = {Proceedings of the IEEE/CVF Conference on Computer Vision and Pattern Recognition (CVPR)},
  pages     = {16632--16642},
  year      = {2023},
  doi       = {10.1109/CVPR52729.2023.01596}
}

@inproceedings{johnson2023unbiased,
  author    = {Erik C. M. Johnson and Marc Habermann and Soshi Shimada and Vladislav Golyanik and Christian Theobalt},
  title     = {Unbiased 4D: Monocular 4D Reconstruction with a Neural Deformation Model},
  booktitle = {Proceedings of the IEEE/CVF Conference on Computer Vision and Pattern Recognition Workshops (CVPRW)},
  doi       = {10.1109/CVPRW59228.2023.00701},
  pages     = {6598--6607},
  year      = {2023}
}

@article{kerbl20233d,
  author    = {Bernhard Kerbl and Georgios Kopanas and Thomas Leimk{\"u}hler and George Drettakis},
  title     = {{3D} Gaussian Splatting for Real-Time Radiance Field Rendering},
  journal   = {ACM Transactions on Graphics (TOG)},
  volume    = {42},
  number    = {4},
  articleno = {139},
  pages     = {139:1--139:14},
  year      = {2023},
  doi       = {10.1145/3592433}
}

@inproceedings{wu20244d,
  author    = {Guanjun Wu and Taoran Yi and Jiemin Fang and Lingxi Xie and Xiaopeng Zhang and Wei Wei and
               Wenyu Liu and Qi Tian and Xinggang Wang},
  title     = {{4D} Gaussian Splatting for Real-Time Dynamic Scene Rendering},
  booktitle = {Proceedings of the IEEE/CVF Conference on Computer Vision and Pattern Recognition (CVPR)},
  pages     = {20310--20320},
  year      = {2024},
  doi       = {10.1109/CVPR52733.2024.01920}
}

@inproceedings{luiten2024dynamic,
  author    = {Jonathon Luiten and Georgios Kopanas and Bastian Leibe and Deva Ramanan},
  title     = {Dynamic 3D Gaussians: Tracking by Persistent Dynamic View Synthesis},
  booktitle = {International Conference on 3D Vision (3DV)},
  doi       = {10.1109/3DV62453.2024.00044},
  pages     = {800--809},
  year      = {2024}
}

@inproceedings{liu2025dynamic,
  author    = {Isabella Liu and Hao Su and Xiaolong Wang},
  title     = {Dynamic Gaussians Mesh: Consistent Mesh Reconstruction from Dynamic Scenes},
  booktitle = {The Thirteenth International Conference on Learning Representations (ICLR)},
  year      = {2025},
  doi       = {10.48550/arXiv.2404.12379}
}

@inproceedings{zhang2025dynamic,
  author    = {Shuai Zhang and Guanjun Wu and Zhoufeng Xie and Xinggang Wang and Bin Feng and Wenyu Liu},
  title     = {Dynamic 2D Gaussians: Geometrically Accurate Radiance Fields for Dynamic Objects},
  booktitle = {Proceedings of the 33rd ACM International Conference on Multimedia (MM)},
  pages     = {8144--8153},
  year      = {2025},
  note      = {doi:10.1145/3746027.3755328},
  doi       = {10.1145/3746027.3755328}
}

@inproceedings{ebbed2026moangelo,
  author    = {Mohamed Ebbed and Zorah L{\"a}hner},
  title     = {{MoAngelo}: Motion-Aware Neural Surface Reconstruction for Dynamic Scenes},
  booktitle = {International Conference on 3D Vision (3DV)},
  doi       = {10.1109/3DV69130.2026.00104},
  pages     = {1041--1050},
  year      = {2026}
}

@inproceedings{kim2026dysurface,
  author    = {Minje Kim and Younghyun Noh and Jaesoon Kim and Tae-Kyun Kim},
  title     = {DySurface: Consistent 4D Surface Reconstruction via Bridging Explicit Gaussians and Implicit Functions},
  booktitle = {Advances in Neural Information Processing Systems (NeurIPS)},
  year      = {2026},
  note      = {arXiv:2605.10360},
  doi       = {10.48550/arXiv.2605.10360}
}

@inproceedings{park2019deepsdf,
  author    = {Jeong Joon Park and Peter Florence and Julian Straub and Richard Newcombe and Steven Lovegrove},
  title     = {{DeepSDF}: Learning Continuous Signed Distance Functions for Shape Representation},
  booktitle = {Proceedings of the IEEE/CVF Conference on Computer Vision and Pattern Recognition (CVPR)},
  pages     = {165--174},
  year      = {2019},
  doi       = {10.1109/CVPR.2019.00025}
}

@inproceedings{liao2018deep,
  author    = {Yiyi Liao and Simon Donn{\'e} and Andreas Geiger},
  title     = {Deep Marching Cubes: Learning Explicit Surface Representations},
  booktitle = {Proceedings of the IEEE/CVF Conference on Computer Vision and Pattern Recognition (CVPR)},
  pages     = {2916--2925},
  year      = {2018},
  doi       = {10.1109/CVPR.2018.00308}
}

@inproceedings{remelli2020meshsdf,
  author    = {Edoardo Remelli and Artem Lukoianov and Stephan Richter and Benoit Guillard and
               Timur Bagautdinov and Pierre Baque and Pascal Fua},
  title     = {{MeshSDF}: Differentiable Iso-Surface Extraction},
  booktitle = {Advances in Neural Information Processing Systems (NeurIPS)},
  pages     = {22468--22478},
  year      = {2020},
  doi       = {10.48550/arXiv.2006.03997}
}

@inproceedings{wei2025neumanifold,
  author    = {Xinyue Wei and Fanbo Xiang and Sai Bi and Anpei Chen and Kalyan Sunkavalli and Zexiang Xu and Hao Su},
  title     = {{NeuManifold}: Neural Watertight Manifold Reconstruction with Efficient and High-Quality Rendering Support},
  booktitle = {Proceedings of the IEEE/CVF Winter Conference on Applications of Computer Vision (WACV)},
  pages     = {731--741},
  year      = {2025},
  doi       = {10.1109/WACV61041.2025.00081}
}

@inproceedings{Karras:2012:MPC:2383795.2383801,
  author    = {Tero Karras},
  title     = {Maximizing Parallelism in the Construction of {BVHs}, Octrees, and K-d Trees},
  booktitle = {Proceedings of the Fourth ACM SIGGRAPH / Eurographics Conference on High-Performance Graphics (EGGH)},
  pages     = {33--37},
  year      = {2012},
  note      = {doi:10.2312/EGGH/HPG12/033-037},
  doi       = {10.2312/EGGH/HPG12/033-037}
}

@article{vanKaick2011,
  author  = {Oliver van Kaick and Hao Zhang and Ghassan Hamarneh and Daniel Cohen-Or},
  title   = {A Survey on Shape Correspondence},
  journal = {Computer Graphics Forum},
  volume  = {30},
  number  = {6},
  pages   = {1681--1707},
  year    = {2011},
  doi       = {10.1111/j.1467-8659.2011.01884.x}
}

@article{sahillioglu2020,
  author  = {Yusuf Sahillio{\u{g}}lu},
  title   = {Recent Advances in Shape Correspondence},
  journal = {The Visual Computer},
  volume  = {36},
  number  = {8},
  pages   = {1705--1721},
  year    = {2020},
  doi       = {10.1007/s00371-019-01760-0}
}

@article{ovsjanikov2012functional,
  author    = {Maks Ovsjanikov and Mirela Ben{-}Chen and Justin Solomon and Adrian Butscher and Leonidas Guibas},
  title     = {Functional Maps: A Flexible Representation of Maps Between Shapes},
  journal   = {ACM Transactions on Graphics (TOG)},
  volume    = {31},
  number    = {4},
  articleno = {30},
  pages     = {30:1--30:11},
  year      = {2012},
  doi       = {10.1145/2185520.2185526}
}

@inproceedings{litany2017deep,
  author    = {Or Litany and Tal Remez and Emanuele Rodol\`a and Alexander M. Bronstein and Michael M. Bronstein},
  title     = {Deep Functional Maps: Structured Prediction for Dense Shape Correspondence},
  booktitle = {Proceedings of the IEEE/CVF International Conference on Computer Vision (ICCV)},
  pages     = {5660--5668},
  year      = {2017},
  doi       = {10.1109/ICCV.2017.603}
}

@inproceedings{groueix20183d,
  author    = {Thibault Groueix and Matthew Fisher and Vladimir G. Kim and Bryan C. Russell and Mathieu Aubry},
  title     = {{3D-CODED}: {3D} Correspondences by Deep Deformation},
  booktitle = {Computer Vision -- ECCV 2018: 15th European Conference, Munich, Germany, September 8--14, 2018, Proceedings, Part II},
  series    = {Lecture Notes in Computer Science},
  volume    = {11206},
  pages     = {235--251},
  year      = {2018},
  doi       = {10.1007/978-3-030-01216-8_15}
}

@inproceedings{eisenberger2021neuromorph,
  author    = {Marvin Eisenberger and David Novotny and Gael Kerchenbaum and Patrick Labatut and
               Natalia Neverova and Daniel Cremers and Andrea Vedaldi},
  title     = {{NeuroMorph}: Unsupervised Shape Interpolation and Correspondence in One Go},
  booktitle = {Proceedings of the IEEE/CVF Conference on Computer Vision and Pattern Recognition (CVPR)},
  doi       = {10.1109/CVPR46437.2021.00739},
  pages     = {7469--7479},
  year      = {2021}
}

@article{cao2023unsupervised,
  author    = {Dongliang Cao and Paul Roetzer and Florian Bernard},
  title     = {Unsupervised Learning of Robust Spectral Shape Matching},
  journal   = {ACM Transactions on Graphics (TOG)},
  volume    = {42},
  number    = {4},
  articleno = {132},
  pages     = {132:1--132:15},
  year      = {2023},
  note      = {doi:10.1145/3592107},
  doi       = {10.1145/3592107}
}

@inproceedings{bastianxie2024hybrid,
  author    = {Lennart Bastian and Yizheng Xie and Nassir Navab and Zorah L{\"a}hner},
  title     = {Hybrid Functional Maps for Crease-Aware Non-Isometric Shape Matching},
  booktitle = {Proceedings of the IEEE/CVF Conference on Computer Vision and Pattern Recognition (CVPR)},
  doi       = {10.1109/CVPR52733.2024.00319},
  pages     = {3313--3323},
  year      = {2024}
}

@inproceedings{Merrouche_2023_BMVC,
  author    = {Aymen Merrouche and Jo{\~a}o Pedro Cova Regateiro and Stefanie Wuhrer and Edmond Boyer},
  title     = {Deformation-Guided Unsupervised Non-Rigid Shape Matching},
  booktitle = {British Machine Vision Conference (BMVC)},
  pages     = {417--428},
  year      = {2023},
  doi       = {10.48550/arXiv.2311.15668}
}

@inproceedings{roetzer2026fast,
  author    = {Paul Roetzer and Johan Thunberg and Zorah L{\"a}hner and Florian Bernard},
  title     = {Fast Markov Random Field Optimisation for Topologically Noisy {3D} Shape Matching},
  booktitle = {Proceedings of the IEEE/CVF Conference on Computer Vision and Pattern Recognition (CVPR)},
  pages     = {24162--24172},
  year      = {2026}
}

@article{loper2023smpl,
  author    = {Matthew Loper and Naureen Mahmood and Javier Romero and Gerard Pons-Moll and Michael J. Black},
  title     = {{SMPL}: A Skinned Multi-Person Linear Model},
  journal   = {ACM Transactions on Graphics (Proc. SIGGRAPH Asia)},
  volume    = {34},
  number    = {6},
  articleno = {248},
  pages     = {248:1--248:16},
  year      = {2015},
  doi       = {10.1145/2816795.2818013}
}

@inproceedings{zuffi20173d,
  author    = {Silvia Zuffi and Angjoo Kanazawa and David W. Jacobs and Michael J. Black},
  title     = {{3D} Menagerie: Modeling the {3D} Shape and Pose of Animals},
  booktitle = {Proceedings of the IEEE/CVF Conference on Computer Vision and Pattern Recognition (CVPR)},
  pages     = {5524--5532},
  year      = {2017},
  doi       = {10.1109/CVPR.2017.586}
}

@inproceedings{alldieck2018detailed,
  author    = {Thiemo Alldieck and Marcus A. Magnor and Weipeng Xu and Christian Theobalt and Gerard Pons-Moll},
  title     = {Detailed Human Avatars from Monocular Video},
  booktitle = {International Conference on 3D Vision (3DV)},
  pages     = {98--109},
  year      = {2018},
  note      = {doi:10.1109/3DV.2018.00022},
  doi       = {10.1109/3DV.2018.00022}
}

@article{pons2017clothcap,
  author    = {Gerard Pons-Moll and Sergi Pujades and Sonny Hu and Michael J. Black},
  title     = {{ClothCap}: Seamless 4D Clothing Capture and Retargeting},
  journal   = {ACM Transactions on Graphics (TOG)},
  volume    = {36},
  number    = {4},
  articleno = {73},
  pages     = {73:1--73:15},
  year      = {2017},
  doi       = {10.1145/3072959.3073711}
}

@inproceedings{von2018recovering,
  author    = {Timo von Marcard and Roberto Henschel and Michael J. Black and Bodo Rosenhahn and Gerard Pons-Moll},
  title     = {Recovering Accurate {3D} Human Pose in the Wild Using {IMUs} and a Moving Camera},
  booktitle = {Computer Vision -- ECCV 2018: 15th European Conference, Munich, Germany, September 8--14, 2018, Proceedings, Part X},
  series    = {Lecture Notes in Computer Science},
  volume    = {11214},
  pages     = {614--631},
  year      = {2018},
  doi       = {10.1007/978-3-030-01249-6_37}
}

@inproceedings{palafox2021npms,
  author    = {Pablo Palafox and Alja{\v{z}} Bo{\v{z}}i{\v{c}} and Justus Thies and Matthias Nie{\ss}ner and Angela Dai},
  title     = {{NPMs}: Neural Parametric Models for 3D Deformable Shapes},
  booktitle = {Proceedings of the IEEE/CVF International Conference on Computer Vision (ICCV)},
  pages     = {12675--12685},
  year      = {2021},
  doi       = {10.1109/ICCV48922.2021.01246}
}

@inproceedings{palafox2022spams,
  author    = {Pablo Palafox and Nikolaos Sarafianos and Tony Tung and Angela Dai},
  title     = {{SPAMs}: Structured Implicit Parametric Models},
  booktitle = {Proceedings of the IEEE/CVF Conference on Computer Vision and Pattern Recognition (CVPR)},
  doi       = {10.1109/CVPR52688.2022.01251},
  pages     = {12841--12850},
  year      = {2022}
}

@inproceedings{bogo2014faust,
  author    = {Federica Bogo and Javier Romero and Matthew Loper and Michael J. Black},
  title     = {{FAUST}: Dataset and Evaluation for 3D Mesh Registration},
  booktitle = {Proceedings of the IEEE Conference on Computer Vision and Pattern Recognition (CVPR)},
  pages     = {3794--3801},
  year      = {2014},
  note      = {doi:10.1109/CVPR.2014.491},
  doi       = {10.1109/CVPR.2014.491}
}

@article{armando20234dhumanoutfit,
  author  = {Matthieu Armando and Laurence Boissieux and Edmond Boyer and Jean-S{\'e}bastien Franco and
             Martin Humenberger and Christophe Legras and Vincent Leroy and Mathieu Marsot and
             Julien Pansiot and Sergi Pujades and Rim Rekik and Gr{\'e}gory Rogez and
             Anilkumar Swamy and Stefanie Wuhrer},
  title   = {{4DHumanOutfit}: A Multi-Subject 4D Dataset of Human Motion Sequences in Varying Outfits Exhibiting Large Displacements},
  journal = {Computer Vision and Image Understanding},
  volume  = {237},
  pages   = {103836},
  year    = {2023},
  note    = {},
  doi       = {10.1016/j.cviu.2023.103836}
}

@inproceedings{wang20244d,
  author    = {Wenbo Wang and Hsuan-I Ho and Chen Guo and Boxiang Rong and Artur Grigorev and Jie Song and
               Juan Jose Zarate and Otmar Hilliges},
  title     = {{4D-DRESS}: A 4D Dataset of Real-World Human Clothing with Semantic Annotations},
  booktitle = {Proceedings of the IEEE/CVF Conference on Computer Vision and Pattern Recognition (CVPR)},
  pages     = {550--560},
  year      = {2024},
  note      = {Project and data: \url{https://eth-ait.github.io/4d-dress}},
  doi       = {10.1109/CVPR52733.2024.00059}
}

@article{yunus2024recent,
  author  = {Raza Yunus and Jan Eric Lenssen and Michael Niemeyer and Yiyi Liao and Christian Rupprecht and
             Christian Theobalt and Gerard Pons-Moll and Jia-Bin Huang and Vladislav Golyanik and Eddy Ilg},
  title   = {Recent Trends in 3D Reconstruction of General Non-Rigid Scenes},
  journal = {Computer Graphics Forum},
  volume  = {43},
  number  = {2},
  pages   = {e15062},
  year    = {2024},
  note    = {Eurographics 2024 State-of-the-Art Report},
  doi       = {10.1111/cgf.15062}
}

@inproceedings{zhuravlev2026non,
  title={Non-Rigid 3D Shape Correspondences: From Foundations to Open Challenges and Opportunities},
  author={Zhuravlev, Aleksei and Bastian, Lennart and Cao, Dongliang and Amrani, N El and Roetzer, Paul and Ehm, Viktoria and Marin, Riccardo and Nishizawa, Hiroki and Morishima, Shigeo and Theobalt, Christian and Navab, Nassir and Cremers, Daniel and Bernard, Florian and L{\"a}hner, Zorah and Golyanik, Vladislav},
  booktitle={Computer Graphics Forum},
  year={2026},
  doi       = {10.1111/cgf.70397}
}

@inproceedings{sorkine2007rigid,
  title={As-rigid-as-possible surface modeling},
  author={Sorkine, Olga and Alexa, Marc},
  booktitle={Eurographics Symposium on Geometry Processing (SGP)},
  pages={109--116},
  year={2007},
  note={doi:10.2312/SGP/SGP07/109-116},
  doi       = {10.2312/SGP/SGP07/109-116}
}

@inproceedings{nealen2006laplacian,
  title={Laplacian mesh optimization},
  author={Nealen, Andrew and Igarashi, Takeo and Sorkine, Olga and Alexa, Marc},
  booktitle={Proceedings of the 4th International Conference on Computer Graphics and Interactive Techniques in Australasia and Southeast Asia (GRAPHITE)},
  pages={381--389},
  year={2006},
  note={doi:10.1145/1174429.1174494},
  doi       = {10.1145/1174429.1174494}
}

@inproceedings{kingma2014adam,
  author    = {Diederik P. Kingma and Jimmy Ba},
  title     = {Adam: A Method for Stochastic Optimization},
  booktitle = {3rd International Conference on Learning Representations (ICLR)},
  year      = {2015},
  doi       = {10.48550/arXiv.1412.6980}
}

@inproceedings{toussaint2025probesdf,
  author    = {Briac Toussaint and Diego Thomas and Jean-S{\'e}bastien Franco},
  title     = {{ProbeSDF}: Light Field Probes for Neural Surface Reconstruction},
  booktitle = {Proceedings of the IEEE/CVF Conference on Computer Vision and Pattern Recognition (CVPR)},
  doi       = {10.1109/CVPR52734.2025.01030},
  pages     = {11026--11035},
  year      = {2025}
}

@inproceedings{de2007marker,
  title={Marker-less deformable mesh tracking for human shape and motion capture},
  author={De Aguiar, Edilson and Theobalt, Christian and Stoll, Carsten and Seidel, Hans-Peter},
  booktitle={Proceedings of the IEEE/CVF Conference on Computer Vision and Pattern Recognition (CVPR)},
  pages={1--8},
  year={2007},
  organization={IEEE},
  doi       = {10.1109/CVPR.2007.383296}
}

@article{robertini2017multi,
  title={Multi-view performance capture of surface details},
  author={Robertini, Nadia and Casas, Dan and De Aguiar, Edilson and Theobalt, Christian},
  journal={International Journal of Computer Vision},
  volume={124},
  number={1},
  pages={96--113},
  year={2017},
  publisher={Springer},
  doi       = {10.1007/s11263-016-0979-1}
}

@inproceedings{10.1145/37402.37422,
author = {Lorensen, William E. and Cline, Harvey E.},
title = {Marching cubes: A high resolution 3D surface construction algorithm},
year = {1987},
booktitle = {SIGGPRAH},
issue_date = {July 1987},
volume = {21},
number = {4},
issn = {0097-8930},
url = {https://doi.org/10.1145/37402.37422},
doi = {10.1145/37402.37422},
month = aug,
pages = {163–169},
numpages = {7}
}
